\documentclass[11pt]{article}

\usepackage[preprint]{acl}

\usepackage{times} 
\usepackage{latexsym}

\usepackage[T1]{fontenc}

\usepackage[utf8]{inputenc}

\usepackage{microtype}

\usepackage{inconsolata}

\usepackage{graphicx}
\usepackage{amsmath,amssymb}
\usepackage{booktabs}
\usepackage{multirow}
\usepackage[table]{xcolor}
\usepackage{algorithm}
\usepackage{algpseudocode}

\title{HarnessWorld: Experience-Guided Multi-Step Lookahead\\for Efficient Recursive Self-Improvement of Agent Harnesses}

\author{%
  Jiakang Yu\textsuperscript{1,2}\thanks{Work done as a visiting student at SUSTech.}
  \quad Yun Chen\textsuperscript{3}
  \quad Jian Yang\textsuperscript{4}
  \quad Pinyan Lu\textsuperscript{3}
  \quad Guanhua Chen\textsuperscript{1} \\
  \textsuperscript{1}Southern University of Science and Technology\quad
  \textsuperscript{2}Jianghan University \\
  \textsuperscript{3}Shanghai University of Finance and Economics\quad
  \textsuperscript{4}Beihang University}

\begin{document}
\maketitle
\begin{abstract}
Recursive self-improvement allows agents to automate part of harness design by revising the software that governs how they act.
Testing candidate edits across tasks requires repeated model calls and environment interactions.
A world model could reduce this cost by predicting edit effects before execution.
Yet one-step predictions of task performance can undervalue edits that enable later gains. As the harness evolves, a world model may misjudge new edits without learning from earlier execution feedback.
We introduce \textbf{HarnessWorld}, which models harness edits as state transitions and jointly predicts agent behavior and task performance.
During multi-step lookahead, HarnessWorld proposes follow-up edits from predicted successor states and ranks paths by a weighted average of predicted task scores.
It evaluates only the first edit of the highest-scoring path on real tasks and updates its World Model online from accumulated execution feedback.
In our main experiments, HarnessWorld achieves higher overall Task Goal Completion on AppWorld and a higher overall Mean Final Score on ScienceWorld than exhaustive candidate evaluation.
It reduces scored task executions by over 60\% on each benchmark and end-to-end GPU hours by 44.2\% on AppWorld and 42.9\% on ScienceWorld.
The code is available at \href{https://github.com/kaka-yjk/HarnessWorld}{\mbox{https://github.com/kaka-yjk/HarnessWorld}}.
\end{abstract}

\section{Introduction}

In recursive self-improvement (RSI), an AI system uses experience and feedback to revise itself, with each revision providing the starting point for further improvement~\cite{liu2026recursiveselfimprovementai}.
An agent's harness is the software layer that orchestrates workflows and manages prompts, memory, skills, and tools~\cite{wei2026selfevolvingagentharness}.
Manually adapting this layer to each model's behavior requires repeated engineering effort.
Agents can use RSI to automate this adaptation by revising their own harnesses while keeping the underlying model weights fixed~\cite{zhang2026selfharnessharnessesimprove}.

\begin{figure}[!t]
    \centering
    \includegraphics[width=\columnwidth]{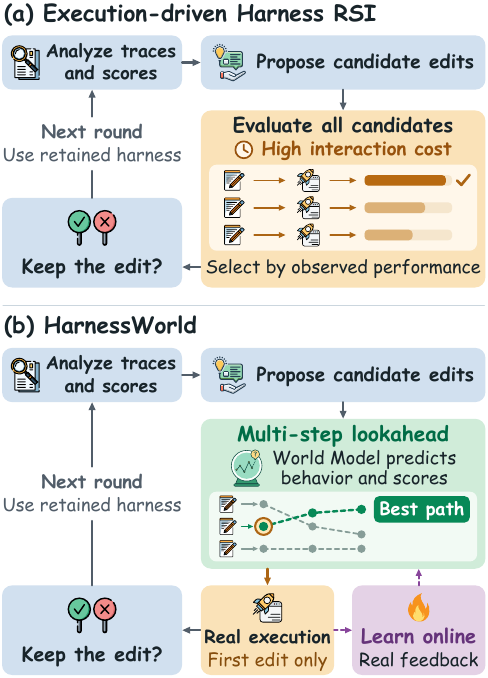}
    \caption{\textbf{Comparison of execution-driven harness evolution and HarnessWorld.}
    (a) All candidate edits are evaluated on real tasks before selection.
    (b) HarnessWorld uses multi-step lookahead to select one edit for real evaluation and then updates its World Model online using the resulting feedback.}
    \label{fig:motivation}
\end{figure}

Execution-driven approaches test candidate edits by running the agent with each modified harness on benchmark tasks~\cite{COLM2026_fde1a69a,zhang2026selfharnessharnessesimprove}.
In interactive environments, this process requires model calls and environment interactions even for edits that are ultimately discarded.
The resulting evaluation cost accumulates across candidate edits, tasks, and optimization rounds~\cite{park2026autosaddler}.

Inspired by language world models that simulate the consequences of actions~\cite{zuo2026qwenagentworldlanguageworldmodels,li-etal-2026-word,yang2026scalingautomaticresearchagents,fang-etal-2025-webevolver}, we ask how predictions of agent behavior and task performance can guide the selection of harness edits for real evaluation and how the resulting feedback can improve subsequent predictions.
This raises two challenges. First, an edit's immediate effect on task performance may not reflect the opportunities it creates for subsequent improvement.
Second, without learning from the observed outcomes of earlier edits, a world model may struggle to predict the effects of new edits as the harness evolves.

We introduce \textbf{HarnessWorld}, a framework that uses a world model to guide efficient recursive self-improvement of agent harnesses. We model each candidate edit as a potential transition between states defined by the harness, agent behavior, and task performance. Given the current state and a candidate edit from the Proposer, the World Model (WM) predicts the resulting behavior and task performance. As shown in Figure~\ref{fig:motivation}, HarnessWorld builds a hypothetical path for each candidate during \emph{lookahead planning}. Along each path, the Proposer uses the edited harness and the World Model's predictions to generate follow-up edits. HarnessWorld scores each path by taking a weighted average of the predicted task scores across its steps and evaluates only the first edit of the highest-scoring path on real tasks. For \emph{online learning}, HarnessWorld updates the World Model using the accumulated transitions from both accepted and rejected edits. The updated World Model then guides multi-step lookahead from the retained harness in the next round.

Our main contributions are as follows:
\begin{itemize}
    \item We formalize harness edit dynamics as conditional state transitions and jointly model the resulting agent behavior and task performance given the current state and a candidate edit.
    \item We introduce \textbf{HarnessWorld}, which selects an edit for real evaluation through multi-step lookahead. It uses the resulting feedback to update its World Model online and guide subsequent lookahead.
    \item In our main experiments, HarnessWorld achieves higher overall scores than \textit{Full Evaluation} with over $60\%$ fewer scored task executions on each benchmark. At matched execution counts on AppWorld, it outperforms \textit{Online WM (Single-Step)} and \textit{Frozen WM (Multi-Step)} by $7.8$ and $12.6$ percentage points in overall Task Goal Completion, respectively. We compare edit rankings, track selection regret, and assess behavior modeling through ablations.
\end{itemize}

\section{Related Work}

\subsection{RSI of Agent Harnesses}

Approaches to self-improvement differ in what they modify~\cite{chen2026recursiveselfimprovementaibounded}.
The G\"odel machine rewrites its own code only after proving that a proposed change is beneficial~\cite{Schmidhuber2007}.
In language agents, Reflexion stores reflections on task feedback in episodic memory~\cite{NEURIPS2023_1b44b878}, while Voyager builds a library of executable skills~\cite{wang2024tmlr-voyager}.
In one approach to ADAS, a meta agent draws on previously evaluated designs to program new agents~\cite{ICLR2025_36b7acf6}.
SICA edits its own codebase~\cite{robeyns2025selfimprovingcodingagent}, while the Darwin G\"odel Machine iteratively modifies coding agents and archives the resulting variants~\cite{ICLR2026_aa5f5e6e}.
Hyperagents can also modify the procedure that generates subsequent revisions~\cite{zhang2026hyperagents}.

One line of work optimizes the agent harness while keeping the underlying model fixed~\cite{wei2026selfevolvingagentharness}.
Meta-Harness optimizes executable harnesses using coding agents and execution feedback~\cite{COLM2026_fde1a69a}.
AHE~\cite{lin2026agenticharnessengineeringobservabilitydriven}, Self-Harness~\cite{zhang2026selfharnessharnessesimprove}, and HarnessCompass~\cite{zhang2026harnesscompassguidingautomaticharness} guide revisions through observability, self-diagnosis, and global constraints, respectively.
Harness$^2$ reuses refined harnesses across tasks~\cite{xu2026harness2recursiveagentharnessing}, while Evo-Harness distills individual execution traces into reusable skills~\cite{wei-etal-2026-evo}.

To select edits without external grading, RHO uses pairwise self-preference to compare proposals derived from past trajectories~\cite{pan-etal-2026-evolving}.
RRSI regularizes proposal generation and candidate selection to reduce overfitting~\cite{xia2026rrsiregularizedrecursiveselfimprovement}.
HarnessPro uses LLM-generated tests and Pareto-based selection to balance performance and cost~\cite{pan2026harnessprorecursiveharnessselfimprovement}.
ParetoSaddler uses repeated measurements of quality and cost to select candidates for further refinement, deferring the final deployment decision~\cite{qian2026paretosaddlerparetoguidedoptimizationagent}.
HarnessWorld ranks hypothetical edit paths by predicted task performance and evaluates only the first edit of the highest-scoring path on real tasks.

\subsection{World Models for Language Agents}

World models predict the consequences of actions to support planning~\cite{10.1145/3746449}.
Applications range from simulating visual dynamics~\cite{NEURIPS2018_2de5d166} and interactive environments~\cite{pmlr-v235-bruce24a} to predicting the next textual state~\cite{li-etal-2026-word} or web observation~\cite{fang-etal-2025-webevolver}.
Qwen-AgentWorld learns from interaction trajectories~\cite{zuo2026qwenagentworldlanguageworldmodels}, while CoMAP jointly evolves world models and agent policies~\cite{liu-etal-2026-comap}.
WorldEvolver augments a frozen world model's context with observed transitions and rules derived from prediction errors~\cite{zhang-etal-2026-self-evolving}.
EvoBelief tests hypotheses about environment dynamics using subsequent observations or controlled experiments~\cite{wang2026evobelieffalsifiableworldmodels}, while Memento 3 uses prediction errors to refine both a natural-language rulebook and its executable implementation~\cite{zhao2026memento3modelbasedrecursive}.

RSI-Anything uses a world model to select actions and training data~\cite{cui2026rsianythingunlockingrecursiveselfimprovement}.
\citet{lu2026selfimprovingagentsworldmodel} use predicted progress and risk to select or synthesize actions.
WEVA filters action sequences using learned preconditions and executes the first action of the best remaining sequence~\cite{ranaldi-2026-world}.
Beyond action selection, Research World Models use past experiments to estimate the gains from proposed research interventions~\cite{wang2026languagemodelsairesearch}.
LM2LM adds observed outcomes to a frozen Research World Model's context to calibrate its proposal scores~\cite{lin2026languagemodelslearnimprove}.

For agent self-modification, BCO records the expected effects of scaffold edits in a persistent document and updates it after evaluation to guide future proposals~\cite{chen2026beliefcalibratedoptimizationexplicitworld}.
An editable Improvement Dynamics Model predicts task outcomes to guide code revision before evaluation, and a meta agent periodically refines the model's forecasting program using past prediction errors~\cite{xie2026predictmodifylearningimprovement}.
HarnessWorld uses predicted agent behavior and task scores to guide follow-up edits and updates the World Model's parameters online from observed edit transitions.

\section{Methodology}
\label{sec:methodology}

\begin{figure*}[t]
    \centering
    \includegraphics[width=\textwidth]{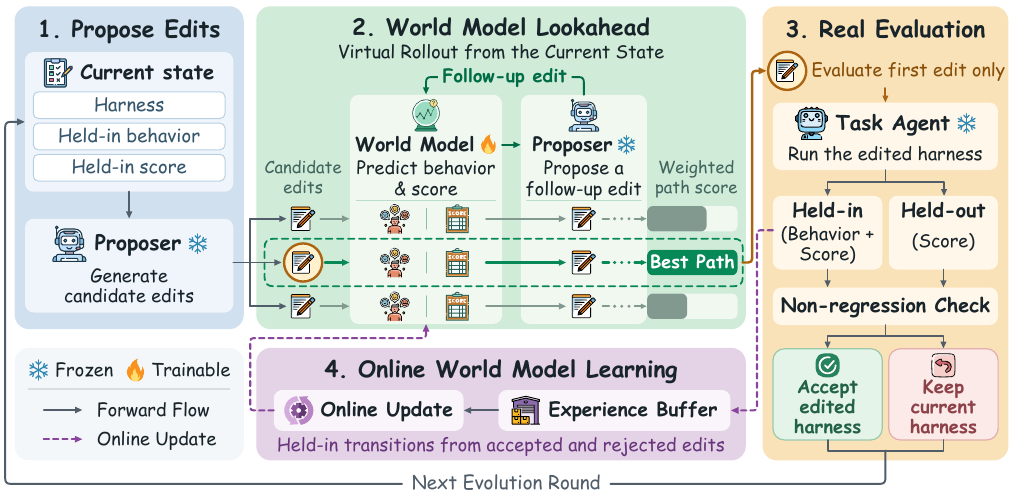}
    \caption{\textbf{Overview of HarnessWorld.} HarnessWorld combines multi-step lookahead for harness edit selection with online World Model learning from execution feedback.}
    \label{fig:framework}
\end{figure*}

\subsection{Overview}
\label{sec:overview}

Figure~\ref{fig:framework} illustrates one round of harness evolution. Let $H_t$ denote the harness retained at the start of round $t$. The Behavior Descriptor uses the Task Agent's held-in execution traces under $H_t$ to construct the behavior state $B_t$, a natural-language summary of recurring execution patterns. The evaluator derives the outcome state $O_t$ from performance measurements on the same tasks. Together, these components define the current state $S_t=(H_t,B_t,O_t)$.

Given the task-domain description $C_X$ and $S_t$, the Proposer generates candidate edits to $H_t$. During multi-step lookahead, the World Model predicts the behavior and outcome states after each edit. The Proposer uses predicted successor states to extend each candidate's hypothetical path with follow-up edits. HarnessWorld ranks paths by the weighted average of their predicted held-in scores. It evaluates only the harness produced by the first edit of the highest-scoring path. Scores on the held-in tasks and a separate held-out validation set jointly determine which harness is retained for the next round. Online training uses observed held-in transitions to update only the World Model's parameters. Algorithm~\ref{alg:harnessworld} in Appendix~\ref{app:algorithm} details the procedure.

\subsection{Problem Formulation: Harness Edit Dynamics}
\label{sec:formulation}

At evolution round $t$, the Proposer generates up to $K$
candidate edits conditioned on the task-domain description
$C_X$ and the current state $S_t$. Removing invalid and duplicate edits yields the candidate set
\begin{equation}
\mathcal{E}_t
=
\{\Delta H_t^1,\ldots,\Delta H_t^{K_t}\},
\qquad K_t\leq K,
\label{eq:candidate-set}
\end{equation}
where $K_t$ denotes the number of remaining edits and $k$ indexes
them in proposal order. Applying each edit
$\Delta H_t^k\in\mathcal{E}_t$ to the current harness
deterministically yields an executable candidate harness:
\begin{equation}
H_{t+1}^{k}
=
\operatorname{Apply}(H_t,\Delta H_t^k).
\label{eq:harness-edit}
\end{equation}
Each candidate edit induces a potential state transition
\begin{equation}
\begin{aligned}
(S_t,\Delta H_t^k)&\rightarrow S_{t+1}^k,\\
S_{t+1}^k&=
(H_{t+1}^{k},B_{t+1}^{k},O_{t+1}^{k}),
\end{aligned}
\label{eq:candidate-state}
\end{equation}
where $B_{t+1}^{k}$ and $O_{t+1}^{k}$ denote the behavior and
outcome states that would be observed if the Task Agent were evaluated
on held-in tasks under $H_{t+1}^{k}$.

Although the code transformation in
Equation~\ref{eq:harness-edit} is deterministic, its
behavioral and performance consequences are unknown prior
to real execution. The World Model predicts the resulting behavior and outcome states
according to
\begin{equation}
(\widehat{B}_{t+1}^k,\widehat{O}_{t+1}^k)
=
W_{\theta_t}(C_X,S_t,\Delta H_t^k),
\label{eq:world-model}
\end{equation}
where $\theta_t$ denotes its parameters at evolution round $t$. Combining the executable candidate harness with these two predictions
yields the predicted successor state
\begin{equation}
\widehat{S}_{t+1}^k
=
(H_{t+1}^{k},\widehat{B}_{t+1}^k,
\widehat{O}_{t+1}^k).
\label{eq:predicted-state}
\end{equation}

Let $q_{\mathrm{in}}(O)$ denote the value of the primary evaluation metric
in a held-in outcome state $O$, with higher values indicating better
task performance. Our objective is to improve edit selection through predictions of
agent behavior and task performance while limiting real evaluation
to the harness produced by the selected edit.

\subsection{World Model-Guided Lookahead Planning}
\label{sec:lookahead}

\paragraph{Edit Path Construction.}
HarnessWorld constructs one hypothetical edit path for each valid candidate
edit $\Delta H_t^k\in\mathcal{E}_t$. Let $D$ denote the maximum lookahead depth, counting the initial candidate
edit as the first step. The $T$ evolution rounds are indexed by
$t\in\{0,\ldots,T-1\}$. With $T-t$ evolution rounds remaining, the effective lookahead depth is
$D_t=\min(D,T-t)$.

For each candidate, we initialize
\begin{equation}
\widehat{S}_{t,0}^{k}=S_t, \
H_{t,0}^{k}=H_t, \
\Delta H_{t,1}^{k}=\Delta H_t^k.
\end{equation}
Depth $d=0$ corresponds to the current state $S_t$, and depth $d=1$ follows
the application of the candidate edit to $H_t$. In path notation, the predicted successor state $\widehat{S}_{t+1}^{k}$ from
Equation~\ref{eq:predicted-state} is written as $\widehat{S}_{t,1}^{k}$.

At each lookahead depth $d$, where $1\leq d\leq D_t$,
the proposed edit is applied to the preceding harness
along the path, and the World Model predicts the resulting
behavior and outcome states:
\begin{equation}
\begin{aligned}
H_{t,d}^{k}
&=
\operatorname{Apply}
(H_{t,d-1}^{k},\Delta H_{t,d}^{k}),\\
(\widehat{B}_{t,d}^{k},\widehat{O}_{t,d}^{k})
&=
W_{\theta_t}
(C_X,\widehat{S}_{t,d-1}^{k},\Delta H_{t,d}^{k}).
\end{aligned}
\label{eq:virtual-transition}
\end{equation}
The resulting harness and the two predictions form the predicted successor
state
\begin{equation}
\widehat{S}_{t,d}^{k}
=
(H_{t,d}^{k},\widehat{B}_{t,d}^{k},
\widehat{O}_{t,d}^{k}).
\label{eq:virtual-state}
\end{equation}

For $d<D_t$, the Proposer samples a follow-up edit conditioned on the
task-domain description $C_X$ and the predicted successor state:
\begin{equation}
\Delta H_{t,d+1}^{k}
\sim
P_{\psi}(\cdot\mid C_X,\widehat{S}_{t,d}^{k}),
\label{eq:virtual-proposal}
\end{equation}
where $P_{\psi}$ denotes the fixed Proposer policy with parameters $\psi$. The predicted behavior state complements the predicted outcome state by
describing execution patterns that can inform the Proposer's next edit.

\paragraph{Path Termination and Scoring.}
A path terminates when the effective lookahead depth
$D_t$ is reached, no valid follow-up edit can be
generated, a harness repeats within the path, or the
World Model produces an invalid prediction. Let $L_t^k$ denote
the number of valid predicted steps on path $k$.
Only candidates with at least one valid predicted step are eligible for
selection.

If an eligible path ends early, its last valid predicted held-in score is
carried forward through depth $D_t$:
\begin{equation}
\widetilde{Y}_{t,d}^{k}
=
q_{\mathrm{in}}\!\left(
\widehat{O}_{t,\min(d,L_t^k)}^{k}
\right).
\label{eq:score-completion}
\end{equation}

The value of candidate $k$ is the weighted average of the predicted held-in
scores along its path:
\begin{equation}
V_t^k
=
\sum_{d=1}^{D_t}
\bar{w}_{t,d}\widetilde{Y}_{t,d}^{k},
\qquad
\bar{w}_{t,d}
=
\frac{w_d}{\sum_{j=1}^{D_t}w_j},
\label{eq:path-value}
\end{equation}
where $w_d$ denotes the weight assigned to depth $d$.
We assign progressively smaller weights to deeper steps
to prioritize the immediate effect of the edit selected
for execution and account for potential error accumulation
along predicted trajectories.
The weights are normalized over the effective lookahead
depth $D_t$.

\paragraph{Candidate Selection.}
Let $\mathcal{I}_t$ denote the set of indices of candidate edits with valid
first-step predictions. HarnessWorld selects
the candidate with the highest predicted path value:
\begin{equation}
k^{*}
=
\arg\max_{k\in\mathcal{I}_t}V_t^k.
\label{eq:candidate-selection}
\end{equation}
Ties are resolved according to proposal order. HarnessWorld evaluates only the harness produced by applying the selected
path's first edit $\Delta H_t^{k^{*}}$ to $H_t$.
If no eligible candidate remains, the current harness
and World Model parameters are retained, and the
evolution proceeds to the next round without new
evaluation feedback.

\subsection{Online World Model Learning from Real Edit Feedback}
\label{sec:online-learning}

\paragraph{Real Evaluation and Harness Retention.}
The selected candidate harness is evaluated on both held-in
and held-out task sets. Held-in execution traces and
performance measurements yield the observed candidate state
\begin{equation}
S_{t+1}^{k^{*}}
=
(H_{t+1}^{k^{*}},B_{t+1}^{k^{*}},O_{t+1}^{k^{*}}).
\label{eq:observed-candidate-state}
\end{equation}

Let $q_{\mathrm{out}}(H)$ denote the primary evaluation
score of harness $H$ on the held-out task set.
We apply the two-split acceptance criterion of Self-Harness
to each benchmark's primary metric~\cite{zhang2026selfharnessharnessesimprove}.
HarnessWorld accepts the candidate exactly when
$q_{\mathrm{in}}(O_{t+1}^{k^{*}})\geq q_{\mathrm{in}}(O_t)$ and
$q_{\mathrm{out}}(H_{t+1}^{k^{*}})\geq q_{\mathrm{out}}(H_t)$, with at
least one strict inequality. The retained state
is updated as
\begin{equation}
S_{t+1}
=
\begin{cases}
S_{t+1}^{k^{*}}, & a_t=1,\\
S_t, & a_t=0,
\end{cases}
\label{eq:state-retention}
\end{equation}
where $a_t\in\{0,1\}$ is the binary acceptance indicator.
Upon acceptance, the stored held-out reference score is
updated to $q_{\mathrm{out}}(H_{t+1}^{k^{*}})$.
Otherwise, it remains $q_{\mathrm{out}}(H_t)$.
A rejected edit does not trigger evaluation of the
next-ranked candidate.

\paragraph{Training on Observed Edit Transitions.}
For each evaluated edit, the World Model takes the task-domain description
$C_X$, the pre-edit state, and the edit itself as input. The training
target consists of the behavior and outcome states observed on held-in
tasks:
\begin{equation}
u_t=(C_X,S_t,\Delta H_t^{k^{*}}),\;
v_t=(B_{t+1}^{k^{*}},O_{t+1}^{k^{*}}).
\label{eq:real-transition}
\end{equation}
Each observed transition is added to the cumulative
experience set:
\begin{equation}
\mathcal{D}_{t+1}
=
\mathcal{D}_t\cup\{(u_t,v_t)\},
\qquad
\mathcal{D}_0=\varnothing.
\label{eq:experience-set}
\end{equation}
The experience set includes transitions from both accepted and rejected
edits.

To update the World Model, HarnessWorld minimizes the autoregressive
prediction loss over the accumulated observed transitions:
\begin{equation}
\begin{aligned}
    \mathcal{L}_{t+1}(\theta) &= -\mathbb{E}_{(u,v)\sim\mathcal{D}_{t+1}} \\
    &\quad \left[\sum_{j=1}^{|v|}\log p_{\theta}(v_j\mid u,v_{<j})\right].
\end{aligned}
\label{eq:online-loss}
\end{equation}
Here, $u$ denotes the serialized model input, $v$ denotes the target
token sequence, and $v_j$ is its $j$-th token. Starting from
$\theta_t$, we optimize the World Model's LoRA parameters
to obtain $\theta_{t+1}$.

Model updates are performed when new real feedback is
available and another evolution round remains. The World Model learns from observed single-step edit transitions, and
HarnessWorld plans over multiple steps by proposing follow-up edits
from predicted successor states.

\section{Experiments}

\subsection{Experimental Setup}
\label{sec:experimental-setup}

\paragraph{Benchmarks and Splits.}
We evaluate HarnessWorld on AppWorld~\cite{trivedi-etal-2024-appworld}, where agents write code to call the APIs of interconnected applications, and ScienceWorld~\cite{wang-etal-2022-scienceworld}, where agents conduct scientific experiments in a text-based environment. We use 90 held-in and 57 held-out tasks on AppWorld and 120 held-in and 60 held-out task instances on ScienceWorld. The held-out splits serve as validation sets for edit acceptance during evolution. Appendix~\ref{app:benchmarks} describes how we construct these splits.

\paragraph{Implementation Details.}
In the main experiments, we run $T=10$ rounds with at most $K=4$ candidate edits per round. HarnessWorld uses a maximum lookahead depth of $D=4$ on AppWorld and $D=3$ on ScienceWorld. The Proposer and Behavior Descriptor share a model but use different prompts. We keep the benchmark environments fixed and train only the World Model's LoRA adapter online. Appendix~\ref{app:configs} reports detailed implementation settings and sensitivity analyses. Appendix~\ref{app:prompts} describes the initial AppWorld harness and its registered edit hooks.

\begin{table*}[t]
    \centering
    \small
    \setlength{\tabcolsep}{3.636pt}
    \renewcommand{\arraystretch}{1.15}
    \resizebox{\textwidth}{!}{%
    \begin{tabular}{lcccccccccc}
        \toprule
        \multirow{3.2}{*}{\textbf{Method}}
        & \multicolumn{5}{c}{\textbf{AppWorld}}
        & \multicolumn{5}{c}{\textbf{ScienceWorld}} \\
        \cmidrule(lr){2-6} \cmidrule(lr){7-11}
        & \multicolumn{3}{c}{\textbf{TGC (\%)\,$\uparrow$}}
        & \multicolumn{2}{c}{\textbf{Cost\,$\downarrow$}}
        & \multicolumn{3}{c}{\textbf{Mean Final Score\,$\uparrow$}}
        & \multicolumn{2}{c}{\textbf{Cost\,$\downarrow$}} \\
        \cmidrule(lr){2-4} \cmidrule(lr){5-6}
        \cmidrule(lr){7-9} \cmidrule(lr){10-11}
        & Held-in & Held-out & Overall & Exec. & GPU (h)
        & Held-in & Held-out & Overall & Exec. & GPU (h) \\
        \midrule

        Initial Harness ($H_0$)
        & $29.4$ & $38.6$ & $33.0$ & --- & ---
        & $39.8$ & $34.5$ & $38.0$ & --- & --- \\
        \cmidrule(lr){1-11}

        Full Evaluation
        & $55.6$ & $\mathbf{71.9}$ & $61.9$ & $8{,}634$ & $162.6$
        & $49.4$ & $\mathbf{46.9}$ & $48.6$ & $10{,}440$ & $84.2$ \\

        Random Selection
        & $33.3$ & $41.2$ & $36.4$ & $3{,}234$ & $\mathbf{56.5}$
        & $41.8$ & $34.5$ & $39.4$ & $3{,}960$ & $\mathbf{30.7}$ \\

        Direct Selection
        & $38.9$ & $46.5$ & $41.8$ & $3{,}234$ & $62.3$
        & $41.8$ & $35.4$ & $39.7$ & $3{,}960$ & $31.2$ \\

        Self-Reflection Selection
        & $35.0$ & $46.5$ & $39.5$ & $3{,}234$ & $63.6$
        & $41.9$ & $38.5$ & $40.8$ & $3{,}960$ & $31.6$ \\

        Frozen WM (Pointwise)
        & $41.1$ & $46.5$ & $43.2$ & $3{,}234$ & $61.5$
        & $43.4$ & $36.3$ & $41.1$ & $3{,}960$ & $37.2$ \\

        Frozen WM (Listwise)
        & $42.8$ & $50.0$ & $45.6$ & $3{,}234$ & $65.3$
        & $43.6$ & $36.2$ & $41.1$ & $3{,}960$ & $37.1$ \\

        Frozen WM (Multi-Step)
        & $48.9$ & $54.4$ & $51.0$ & $3{,}234$ & $68.9$
        & $45.2$ & $41.9$ & $44.1$ & $3{,}960$ & $41.4$ \\

        Online In-Context WM
        & $42.8$ & $61.4$ & $50.0$ & $3{,}234$ & $74.1$
        & $43.6$ & $38.8$ & $42.0$ & $3{,}960$ & $42.9$ \\

        Online WM (Single-Step)
        & $55.0$ & $57.0$ & $55.8$ & $3{,}234$ & $77.3$
        & $43.3$ & $40.2$ & $42.3$ & $3{,}960$ & $43.5$ \\

        \rowcolor{green!8}
        \textbf{HarnessWorld}
        & $\mathbf{58.9}$ & $71.1$ & $\mathbf{63.6}$
        & $\mathbf{3{,}234}$ & $90.7$
        & $\mathbf{51.8}$ & $45.1$ & $\mathbf{49.5}$
        & $\mathbf{3{,}960}$ & $48.1$ \\
        \bottomrule
    \end{tabular}%
    }
    \caption{
        Final performance and computational cost on AppWorld and ScienceWorld. The Initial Harness ($H_0$) row reports performance before evolution, while all other rows report the performance of the final retained harnesses.
    }
    \label{tab:main-results}
\end{table*}

\begin{table}[t]
    \centering
    \small
    \setlength{\tabcolsep}{2.4pt}
    \renewcommand{\arraystretch}{1.15}
    \resizebox{\columnwidth}{!}{%
    \begin{tabular}{lcccc}
        \toprule
        \textbf{Selector}
        & \textbf{Regret}\,$\downarrow$
        & \textbf{Hit@1 (\%)}\,$\uparrow$
        & \textbf{$\rho$}\,$\uparrow$
        & \textbf{MAE}\,$\downarrow$ \\
        \midrule
        Random Selection
        & $7.11$ & $20$ & --- & --- \\
        Direct Selection
        & $5.83$ & $30$ & --- & --- \\
        Self-Reflection Selection
        & $5.44$ & $20$ & --- & --- \\
        Frozen WM (Pointwise)
        & $5.06$ & $30$ & $0.14$ & $9.78$ \\
        Frozen WM (Listwise)
        & $4.39$ & $30$ & $0.14$ & $9.59$ \\
        Frozen WM (Multi-Step)
        & $4.11$ & $50$ & $0.18$ & $9.78$ \\
        Online In-Context WM
        & $4.67$ & $40$ & $0.16$ & $9.83$ \\
        Online WM (Single-Step)
        & $4.28$ & $40$ & $0.18$ & $9.03$ \\
        \rowcolor{green!8}
        \textbf{HarnessWorld}
        & $\mathbf{3.78}$ & $\mathbf{60}$
        & $\mathbf{0.22}$ & $\mathbf{8.39}$ \\
        \bottomrule
    \end{tabular}%
    }
    \caption{
        Candidate selection quality on 10 shared AppWorld candidate pools.
    }
    \label{tab:selection-quality}
\end{table}

\paragraph{Baselines.}
Table~\ref{tab:main-results} compares HarnessWorld with nine baselines, including five World Model variants. \textit{Full Evaluation} selects the candidate with the highest observed held-in score. \textit{Random Selection} samples an edit at random. In \textit{Direct Selection}, the Proposer chooses an edit without a world model. \textit{Self-Reflection Selection} uses LLM-based self-reflection to compare edits.

\textit{Frozen WM (Pointwise)} predicts candidate outcomes independently, while \textit{Frozen WM (Listwise)} predicts them jointly. \textit{Frozen WM (Multi-Step)} ranks edits by predicted path value with a frozen World Model. \textit{Online In-Context WM} adds feedback from earlier rounds of the same run to the frozen World Model's context. \textit{Online WM (Single-Step)} updates the World Model's parameters online. Both methods rank candidate edits by their predicted first-step held-in scores.

\begin{figure*}[t]
    \centering
    \includegraphics[width=\textwidth]{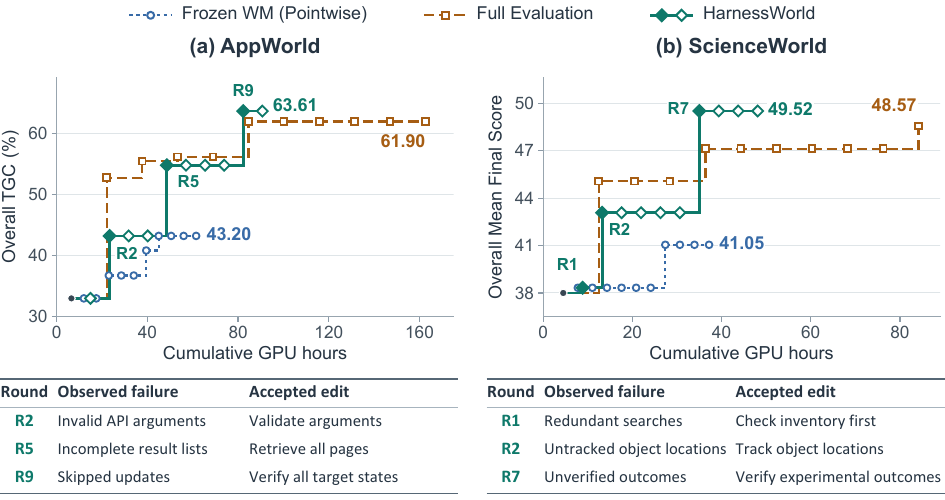}
    \caption{\textbf{Performance of retained harnesses versus cumulative GPU hours.}
The curves show overall TGC on AppWorld and overall Mean Final Score on ScienceWorld.
For HarnessWorld, filled diamonds mark accepted edits and open diamonds indicate that the harness is unchanged.
The tables pair observed failures with accepted edits in the labeled rounds.}
    \label{fig:cost-curve}
\end{figure*}

\paragraph{Evaluation Protocol.}
All evolution methods use the same task splits and candidate limit for each benchmark. In each round, \textit{Full Evaluation} evaluates all valid candidates on held-in tasks, while the other methods evaluate at most one. All methods evaluate only the selected candidate on held-out tasks and apply the acceptance rule in Section~\ref{sec:online-learning}.

We average scores over two independent rollouts per task. We use Task Goal Completion (TGC) as the primary metric for AppWorld and Mean Final Score on its native scale for ScienceWorld. In Table~\ref{tab:main-results}, Overall is the mean of the two split scores weighted by the number of tasks in each split. We measure cost in scored task executions and end-to-end GPU hours.

For Table~\ref{tab:selection-quality}, we compare selectors on 10 shared AppWorld pools from a \textit{Full Evaluation} run, each with at least two distinct valid edits. We use observed held-in TGC only after selection. Regret is the mean gap between the best and selected scores across pools. Hit@1 is the percentage of pools in which the selected edit attains the best score. For World Model variants, we also report mean within-pool Spearman correlation and first-step mean absolute error (MAE). Appendix~\ref{app:benchmarks} details the metrics, cost accounting, and feedback available during selection and online learning.

\subsection{Performance and Efficiency}

\paragraph{Final Performance.}
Table~\ref{tab:main-results} shows that HarnessWorld achieves the highest overall scores on both benchmarks at $K=4$. On AppWorld, overall TGC is $63.6\%$ for HarnessWorld and $61.9\%$ for \textit{Full Evaluation}. The corresponding overall Mean Final Scores on ScienceWorld are $49.5$ and $48.6$. HarnessWorld leads on both held-in splits, while \textit{Full Evaluation} leads on both held-out validation splits.

Appendix~\ref{app:compatibility-test} reports independent test results with Qwen3.8-27B. HarnessWorld achieves $58.9\%$ TGC on unseen AppWorld tasks and a Mean Final Score of $40.7$ on unseen ScienceWorld variants, compared with $56.3\%$ and $38.0$ for \textit{Full Evaluation}.

\paragraph{Computational Cost.}
Compared with \textit{Full Evaluation}, HarnessWorld reduces scored task executions by $62.5\%$ on AppWorld and $62.1\%$ on ScienceWorld. End-to-end GPU hours fall by $44.2\%$ and $42.9\%$, respectively.

On each benchmark, HarnessWorld uses the same number of scored task executions as \textit{Online WM (Single-Step)} and \textit{Frozen WM (Multi-Step)}. On AppWorld, HarnessWorld improves overall TGC over these baselines by $7.8$ and $12.6$ percentage points, respectively, at an additional cost of $13.4$ and $21.8$ GPU hours. On ScienceWorld, the corresponding gains in overall Mean Final Score are $7.2$ and $5.4$ points for $4.6$ and $6.7$ additional GPU hours.

\paragraph{Harness Evolution Across Rounds.}
Figure~\ref{fig:cost-curve} shows that HarnessWorld first surpasses the final score of \textit{Full Evaluation} after its third accepted edit on each benchmark. On AppWorld, overall TGC rises from $54.8\%$ to $63.6\%$ with verification of all target states in round~9. On ScienceWorld, the largest gain occurs in round~7, when the agent verifies experimental outcomes and overall Mean Final Score rises from $43.1$ to $49.5$.

\begin{table}[t]
    \centering
    \small
    \setlength{\tabcolsep}{3pt}
    \renewcommand{\arraystretch}{1.15}
    \resizebox{\columnwidth}{!}{%
    \begin{tabular}{lccc}
        \toprule
        \multirow{2.2}{*}{\textbf{Variant}} 
        & \multicolumn{3}{c}{\textbf{TGC (\%)\,$\uparrow$}} \\
        \cmidrule(lr){2-4}
        & Held-in & Held-out & Overall \\
        \midrule
        \rowcolor{green!8}
        \textbf{HarnessWorld}
        & $\mathbf{58.9}$ & $\mathbf{71.1}$ & $\mathbf{63.6}$ \\
        \cmidrule(lr){1-4}
        w/o Output Behavior 
        & 53.3 & 62.3 & 56.8 \\
        w/o Input Behavior 
        & 52.8 & 57.0 & 54.4 \\
        w/o Behavior State 
        & 43.3 & 59.6 & 49.7 \\
        w/o Behavior-Guided Proposal
        & 54.4 & 56.1 & 55.1 \\
        \bottomrule
    \end{tabular}%
    }
    \caption{
        Behavior state ablations on AppWorld.
    }
    \label{tab:ablations}
\end{table}

\subsection{Analysis}

\paragraph{Prediction and Selection Quality.}
HarnessWorld selects an edit with the highest observed held-in TGC in six of the 10 AppWorld pools in Table~\ref{tab:selection-quality}, compared with three for \textit{Frozen WM (Pointwise)} and five for \textit{Frozen WM (Multi-Step)}. Relative to the latter, HarnessWorld reduces first-step MAE from $9.78$ to $8.39$ percentage points and mean regret from $4.11$ to $3.78$ percentage points. Mean within-pool Spearman correlation rises from $0.18$ to $0.22$.

\paragraph{Effect of Multi-Step Lookahead.}
Appendix~\ref{app:ranking-comparison} compares one-step and multi-step scoring on the same paths regenerated with the World Model checkpoint obtained after nine observed edit transitions. Multi-step scoring changes the ranking in five of nine eligible pools and the selected edit in three. In two of these three pools, it selects an edit with a lower predicted first-step TGC. In the third, it breaks a first-step tie. Across the three pools, mean observed first-step TGC is $1.30$ percentage points lower under multi-step scoring.

In the paired AppWorld case study in Appendix~\ref{app:delayed-gains}, multi-step scoring selects an edit that instructs the agent to record target states. A later edit uses these records to detect and correct omissions. Both branches replan with HarnessWorld after the first edit. The branch that starts with the multi-step choice initially trails in held-in TGC but leads after three more rounds.

\begin{figure}[t]
    \centering
    \includegraphics[width=\columnwidth]{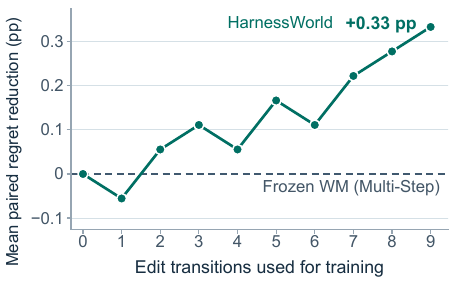}
    \caption{Mean paired reduction in selection regret for each HarnessWorld checkpoint relative to \textit{Frozen WM (Multi-Step)} across the 10 AppWorld pools in Table~\ref{tab:selection-quality}. Values are in held-in TGC percentage points.}
    \label{fig:online-gain}
\end{figure}

\paragraph{Effect of Online Adaptation.}
Figure~\ref{fig:online-gain} compares each of 10 checkpoints from an independent HarnessWorld run with \textit{Frozen WM (Multi-Step)} on all 10 AppWorld pools. After one transition, mean regret is $0.06$ percentage points higher for HarnessWorld than for the frozen baseline. It is lower at each subsequent checkpoint, with a gap of $0.33$ percentage points after nine transitions. Appendix~\ref{app:wm-adaptation} compares offline and online World Model adaptation under one-step selection on AppWorld. \mbox{Appendix~\ref{app:proposer-adaptation}} compares updating the Proposer with updating the World Model under \mbox{multi-step selection}.

\subsection{Ablation Study}
\label{sec:ablations}

Table~\ref{tab:ablations} reports four behavior state ablations on AppWorld, as detailed in Appendix~\ref{app:configs}. All four variants score below HarnessWorld on both the held-in and held-out splits. Overall TGC falls from $63.6\%$ to $56.8\%$ when we remove the World Model's behavior prediction target and to $54.4\%$ when we omit the current behavior state from its input. Removing both yields the lowest overall TGC at $49.7\%$.

To isolate the role of predicted behavior in generating follow-up edits, we retain both World Model prediction targets but withhold the predicted behavior state from the Proposer during lookahead. Overall TGC falls to $55.1\%$, $8.5$ percentage points below HarnessWorld. These results suggest that both modeling agent behavior and using the resulting predictions to guide follow-up edits contribute to task performance.

\section{Conclusion}
To reduce the cost of evaluating harness edits during recursive self-improvement, HarnessWorld uses joint predictions of agent behavior and task performance to guide multi-step lookahead. HarnessWorld evaluates only the first edit of the highest-scoring path on benchmark tasks. If another round remains, it uses the resulting feedback to update the World Model. In a paired AppWorld case study, the branch starting with the edit selected by multi-step lookahead initially trailed in held-in TGC but led after three more rounds. Under multi-step scoring, mean selection regret across 10 shared AppWorld candidate pools was $3.78$ percentage points with online updates and $4.11$ with a frozen World Model. In our main experiments on AppWorld and ScienceWorld, HarnessWorld achieved higher overall scores than \textit{Full Evaluation} with over $60\%$ fewer scored task executions and over $40\%$ fewer end-to-end GPU hours on each benchmark.

\section*{Limitations}
HarnessWorld has three main limitations:
(1)~Acceptance of intermediate edits.
HarnessWorld retains a candidate harness only if neither the held-in nor the held-out score decreases and at least one improves. Even when multi-step lookahead favors an edit, this criterion can prevent its retention if its benefits emerge only after subsequent edits.
(2)~Selective feedback.
Only edits selected for evaluation provide held-in feedback for online learning. If the World Model systematically underestimates task performance along certain edit paths, HarnessWorld may select their first edits less frequently, limiting opportunities to correct these prediction errors.
(3)~Behavior prediction accuracy.
The ablations in Section~\ref{sec:ablations} assess the contribution of behavior modeling to task performance. We do not directly evaluate how closely the predicted behavior states match the execution patterns observed after an edit.

\section*{Ethical Considerations}

HarnessWorld automatically revises agent harnesses based on
predicted and observed edit outcomes. Our experiments are
limited to AppWorld and ScienceWorld. In real-world deployments,
an accepted edit could introduce unsafe tool-use patterns or
unintentionally alter access permissions. These effects could
persist if the agent reuses the modified harness across tasks.
Performance-based acceptance alone cannot guarantee safe
behavior. Deployed systems should maintain audit logs,
support rollback, and require independent safety checks and
human approval for sensitive edits.


\bibliography{custom,anthology}



\appendix


\section{Benchmarks and Evaluation Protocols}
\label{app:benchmarks}

\paragraph{Benchmark Splits.}
For AppWorld, we use the complete official \texttt{train} and \texttt{dev} splits as the held-in and held-out sets, respectively. For each of the 30 ScienceWorld task types, we select four variants from the official \texttt{train} split for the held-in set and two from the official \texttt{dev} split for the held-out set.

\paragraph{Task-Level and Overall Performance Metrics.}
Each task is evaluated using $R_{\mathrm{eval}}=2$
independent rollouts. We first average the rollout scores for each task and then average the resulting task scores within each split.
For a split $s\in\{\mathrm{in},\mathrm{out}\}$, let
$N_s$ denote the number of tasks and $m_{i,r}$ the score
of task $i$ in rollout $r$. The split-level performance
is calculated as
\begin{equation}
\bar{m}_i
=
\frac{1}{R_{\mathrm{eval}}}
\sum_{r=1}^{R_{\mathrm{eval}}}m_{i,r},
\qquad
M_s
=
\frac{1}{N_s}\sum_{i=1}^{N_s}\bar{m}_i.
\label{eq:app-split-metric}
\end{equation}
We use Task Goal Completion (TGC) as the primary metric
for AppWorld and Mean Final Score on its native scale
for ScienceWorld. Overall performance is the
sample-weighted average across the held-in and held-out
splits:
\begin{equation}
M_{\mathrm{overall}}
=
\frac{
N_{\mathrm{in}}M_{\mathrm{in}}
+
N_{\mathrm{out}}M_{\mathrm{out}}
}{
N_{\mathrm{in}}+N_{\mathrm{out}}
}.
\label{eq:app-overall-metric}
\end{equation}

\paragraph{Computational Cost Accounting.}
In Tables~\ref{tab:main-results} and~\ref{tab:pool-size}, the Exec.\ column counts all task executions that yield a valid benchmark score, including evaluations of the initial harness.
For \textit{Full Evaluation}, we count held-in executions for all valid candidates and held-out executions only for the selected candidate in each round.

For each interval with a fixed GPU allocation, we multiply the duration in hours by the number of allocated GPUs.
The GPU (h) column reports the sum across intervals.
This total covers task execution and scoring, behavior summarization, edit proposal and selection, World Model inference including lookahead, and online updates.

\paragraph{Candidate Selection Metrics.}
Let $\mathcal{P}$ denote the set of retained candidate
pools and $\mathcal{C}_i$ the candidate set in pool $i$.
Let $s_{i,k}$ denote the observed held-in performance
of candidate $k$ in pool $i$, and $\hat{k}_i$ the
candidate selected by a given selector. Selection regret is the mean difference across pools between the highest observed held-in score and the score of the selected candidate:
\begin{equation}
\mathrm{Regret}
=
\frac{1}{|\mathcal{P}|}
\sum_{i=1}^{|\mathcal{P}|}
\left[
\max_{k\in\mathcal{C}_i}s_{i,k}
-
s_{i,\hat{k}_i}
\right].
\label{eq:app-regret}
\end{equation}
Hit@1 measures the percentage of pools in which the
selected candidate achieves the best observed held-in
performance:
\begin{equation}
\mathrm{Hit@1}
=
\frac{100}{|\mathcal{P}|}
\sum_{i=1}^{|\mathcal{P}|}
\mathbb{I}
\left[
\hat{k}_i\in
\arg\max_{k\in\mathcal{C}_i}s_{i,k}
\right].
\label{eq:app-hit}
\end{equation}

Here, $\mathbb{I}[\cdot]$ equals one if the condition is true and zero otherwise. Selecting any candidate tied for the highest observed score counts as a hit.

For world-model-based selectors, we compute Spearman's correlation separately within each candidate pool. Let $\mathcal{P}_{\rho}$ contain the pools whose observed held-in scores are not all equal. For candidate $k$ in pool $i$, let $r_{i,k}$ and $u_{i,k}$ denote its within-pool ranks by selector decision score and observed held-in score, respectively, assigning average ranks to ties. When the decision scores in an eligible pool vary, we compute
\begin{equation}
\rho_i =
\frac{\sum_k (r_{i,k}-\bar r_i)(u_{i,k}-\bar u_i)}
     {\sqrt{\sum_k (r_{i,k}-\bar r_i)^2}\sqrt{\sum_k (u_{i,k}-\bar u_i)^2}},
\label{eq:app-spearman}
\end{equation}
where the sums run over $k\in\mathcal{C}_i$.
The mean rank by selector decision score is
$\bar r_i=\frac{1}{|\mathcal{C}_i|}\sum_{k\in\mathcal{C}_i}r_{i,k}$,
and the mean rank by observed held-in score is
$\bar u_i=\frac{1}{|\mathcal{C}_i|}\sum_{k\in\mathcal{C}_i}u_{i,k}$.
If all decision scores in an eligible pool are equal, we assign $\rho_i=0$. Table~\ref{tab:selection-quality} reports the unweighted mean $\rho=|\mathcal{P}_{\rho}|^{-1}\sum_{i\in\mathcal{P}_{\rho}}\rho_i$.

We compute the mean absolute error (MAE) between first-step predictions and observed held-in scores as
\begin{equation}
\mathrm{MAE}
=
\frac{1}{N_{\mathrm{pred}}}
\sum_{(i,k)\in\mathcal{Q}}
\left|
q_{\mathrm{in}}(\widehat{O}_{i,k})
-
s_{i,k}
\right|,
\label{eq:app-mae}
\end{equation}
where $\mathcal{Q}$ contains candidate instances with
valid first-step predictions and $N_{\mathrm{pred}}$
is their total number. Here, $\widehat{O}_{i,k}$ denotes the predicted outcome state after applying candidate edit $k$ in pool $i$ at the first step. For multi-step selection,
the path value provides the candidate decision score,
whereas first-step predictions are used for MAE.

\paragraph{Feedback Sources and Data Isolation.}
We obtain the initial behavior and outcome states by evaluating $H_0$ on held-in tasks.
When scoring candidates, the World Model has access only to held-in feedback available before the current round.
The offline variants in Appendix~\ref{app:wm-adaptation} also use a fixed set of held-in transitions from a separate run.
All World Model parameter updates use only observed held-in transitions.
We use held-out scores for harness acceptance and performance reporting.
We exclude held-out traces and scores from behavior and outcome states, World Model inputs, and training targets.

For each candidate pool in Table~\ref{tab:selection-quality},
\textit{Online WM (Single-Step)} and HarnessWorld use
their respective World Model checkpoints from the start
of the corresponding round in their own evolution runs.
\textit{Online In-Context WM} uses observed held-in
feedback from earlier rounds of its own run as contextual
examples. We use the candidates' observed held-in scores
only to compute metrics after selection. Execution feedback
from the shared candidates is excluded from both parameter
updates and in-context examples.


\section{Detailed Implementation Settings and Sensitivity Analysis}
\label{app:configs}

\paragraph{Model and Hardware.}
We conduct all experiments on a system equipped with four NVIDIA L40 GPUs. In the main experiments, Qwen3.8-27B\footnote{\url{https://huggingface.co/Qwen/Qwen3.8-27B}} serves as the backbone for the Task Agent, Proposer, Behavior Descriptor, and World Model. We use BF16 precision and an inference context window of 262,144 tokens. Thinking mode is disabled for all four roles during inference.

\paragraph{Software Environment.}
We use AppWorld v0.2.0.dev0 and ScienceWorld v1.3.0
for task execution and evaluation.
In the main experiments, both inference and training use PyTorch v2.10.0 with CUDA 12.8.
We perform inference with vLLM v0.17.0 and Transformers
v4.57.6 and update the World Model's LoRA parameters
using Transformers v5.18.0.dev0 and PEFT v0.21.0.

\paragraph{Hyperparameter Settings.}
Table~\ref{tab:app-hyperparams} summarizes the settings for AppWorld and ScienceWorld. The Proposer uses the same decoding settings for initial candidates and hypothetical follow-up edits. Likewise, the World Model uses the same settings for first-step and subsequent predictions. The Behavior Descriptor first summarizes each held-in rollout separately and then aggregates the summaries into a single behavior state for the harness. At the end of each epoch, we use the final batch to update the World Model's LoRA parameters even if it contains fewer than 16 examples.

\begin{table}[t]
    \centering
    \small
    \setlength{\tabcolsep}{2pt}
    \renewcommand{\arraystretch}{1.08}
    \begin{tabular*}{\columnwidth}{@{\extracolsep{\fill}}lrr@{}}
        \toprule
        \textbf{Role} & \textbf{Temperature} & \textbf{Output limit} \\
        \midrule
        Task Agent & 0.0 & 2,048 \\
        Proposer & 0.7 & 16,384 \\
        \multicolumn{3}{@{}l}{Behavior Descriptor} \\
        \quad Execution trace summary & 0.0 & 512 \\
        \quad Behavior state ($B_t$) & 0.0 & 1,024 \\
        World Model & 0.0 & 2,048 \\
        \midrule
    \end{tabular*}\par\nointerlineskip
    \begin{tabular*}{\columnwidth}{@{\extracolsep{\fill}}lr@{}}
        \textbf{Parameter} & \textbf{Value} \\
        \midrule
        Evolution horizon ($T$, rounds) & 10 \\
        Maximum candidate pool size ($K$) & 4 \\
        Evaluation rollouts per task ($R_{\mathrm{eval}}$) & 2 \\
        \multicolumn{2}{@{}l}{Maximum lookahead depth ($D$)} \\
        \quad AppWorld & 4 \\
        \quad ScienceWorld & 3 \\
        Follow-up edits per path extension & 1 \\
        \multicolumn{2}{@{}l@{}}{\makebox[\columnwidth][s]{Raw path weights $(w_1,\ldots,w_5)$\hfill $(0.7,0.2,0.1,0.05,0.025)$}} \\
        Interaction limit per AppWorld task & 50 \\
        Step limit per ScienceWorld task & 100 \\
        LoRA rank ($r$) & 8 \\
        LoRA scaling parameter ($\alpha$) & 16 \\
        LoRA dropout & 0 \\
        LoRA target modules & \texttt{q\_proj}, \texttt{v\_proj} \\
        Optimizer & AdamW \\
        Learning rate & $2\times10^{-5}$ \\
        Weight decay & 0.01 \\
        Gradient clipping threshold & 1.0 \\
        Epochs per update & 3 \\
        Maximum training sequence length & 16,384 tokens \\
        Maximum effective batch size & 16 \\
        \bottomrule
    \end{tabular*}
    \caption{Hyperparameters for decoding, harness evolution, evaluation, and online World Model learning. Output limits are in tokens per generation.}
    \label{tab:app-hyperparams}
\end{table}

\paragraph{Behavior State Ablations.}
In all four variants, the Proposer uses the observed behavior state of the parent harness to generate candidate edits at the start of each round.
The \textit{w/o Output Behavior} variant removes the behavior prediction target.
The \textit{w/o Input Behavior} variant omits behavior from the World Model input during training and inference while retaining both prediction targets. In this variant, the Proposer receives the predicted behavior and outcome states alongside the hypothetical harness code when proposing follow-up edits.
The \textit{w/o Behavior State} variant removes both the behavior input and the behavior prediction target from the World Model. In both variants without a behavior prediction target, the state passed to the Proposer for each follow-up edit contains only the hypothetical harness code and the outcome state predicted at the preceding step.

The \textit{w/o Behavior-Guided Proposal} variant retains the World Model's full state input and both prediction targets. When generating follow-up edits, the Proposer receives the hypothetical harness code and predicted outcome state but has no access to the predicted behavior state. The World Model continues to use the full predicted successor state at the next lookahead step.

\paragraph{Sensitivity to Lookahead Depth.}
Table~\ref{tab:app-sensitivity} reports final scores and end-to-end GPU hours at maximum lookahead depths $D\in\{2,3,4,5\}$.
We selected the default depth for each benchmark based on this comparison.
On~\mbox{AppWorld}, overall TGC peaks at $63.6\%$ for $D=4$.
On~\mbox{ScienceWorld}, overall Mean Final Score peaks at $49.5$ for $D=3$.
Beyond these default depths, scores decline as GPU hours increase.
For $D=1$, see \textit{Online WM (Single-Step)} in Table~\ref{tab:main-results}.

\begin{table}[t]
    \centering
    \small
    \setlength{\tabcolsep}{5.7pt}
    \renewcommand{\arraystretch}{1.12}
    \resizebox{\columnwidth}{!}{%
    \begin{tabular}{lcccc}
        \toprule
        \multirow{2.2}{*}{\textbf{Depth} $D$}
        & \multicolumn{3}{c}{\textbf{Primary metric} $\uparrow$}
        & \multirow{2.2}{*}{\textbf{GPU (h)} $\downarrow$} \\
        \cmidrule(lr){2-4}
        & Held-in & Held-out & Overall & \\
        \midrule
        \multicolumn{5}{@{}l@{}}{\textit{AppWorld}} \\
        $2$
        & $52.8$ & $63.2$ & $56.8$ & $\mathbf{81.8}$ \\
        $3$
        & $55.6$ & $\mathbf{71.9}$ & $61.9$ & $84.8$ \\
        \rowcolor{green!8}
        $4$ (default)
        & $\mathbf{58.9}$ & $71.1$ & $\mathbf{63.6}$ & $90.7$ \\
        $5$
        & $55.0$ & $66.7$ & $59.5$ & $92.4$ \\
        \midrule
        \multicolumn{5}{@{}l@{}}{\textit{ScienceWorld}} \\
        $2$
        & $45.5$ & $41.1$ & $44.0$ & $\mathbf{45.5}$ \\
        \rowcolor{green!8}
        $3$ (default)
        & $\mathbf{51.8}$ & $\mathbf{45.1}$ & $\mathbf{49.5}$ & $48.1$ \\
        $4$
        & $50.8$ & $44.9$ & $48.9$ & $50.6$ \\
        $5$
        & $47.1$ & $42.7$ & $45.6$ & $51.4$ \\
        \bottomrule
    \end{tabular}%
    }
    \caption{Sensitivity to lookahead depth on AppWorld and ScienceWorld.}
    \label{tab:app-sensitivity}
\end{table}

\begin{table}[t]
    \centering
    \small
    \setlength{\tabcolsep}{2.143pt}
    \renewcommand{\arraystretch}{1.15}
    \resizebox{\columnwidth}{!}{%
    \begin{tabular}{clcccrr}
        \toprule
        \multirow{2.2}{*}{$K$}
        & \multirow{2.2}{*}{\textbf{Method}}
        & \multicolumn{3}{c}{\textbf{TGC (\%)} $\uparrow$}
        & \multicolumn{2}{c}{\textbf{Cost} $\downarrow$} \\
        \cmidrule(lr){3-5} \cmidrule(lr){6-7}
        & & Held-in & Held-out & Overall & Exec. & GPU (h) \\
        \midrule
        \multirow{2}{*}{$2$}
        & Full Evaluation & $\mathbf{55.0}$ & $65.8$ & $59.2$ & $5{,}034$ & $104.2$ \\
        & HarnessWorld & $53.9$ & $\mathbf{68.4}$ & $\mathbf{59.5}$ & $\mathbf{3{,}234}$ & $\mathbf{73.4}$ \\
        \midrule
        \rowcolor{green!8}
        & Full Evaluation & $55.6$ & $\mathbf{71.9}$ & $61.9$ & $8{,}634$ & $162.6$ \\
        \rowcolor{green!8}
        \multirow{-2}{*}{$4$}
        & HarnessWorld & $\mathbf{58.9}$ & $71.1$ & $\mathbf{63.6}$ & $\mathbf{3{,}234}$ & $\mathbf{90.7}$ \\
        \midrule
        \multirow{2}{*}{$8$}
        & Full Evaluation & $\mathbf{67.8}$ & $\mathbf{78.9}$ & $\mathbf{72.1}$ & $15{,}834$ & $314.0$ \\
        & HarnessWorld & $64.4$ & $73.7$ & $68.0$ & $\mathbf{3{,}234}$ & $\mathbf{116.9}$ \\
        \bottomrule
    \end{tabular}%
    }
    \caption{Sensitivity to candidate pool size on AppWorld.}
    \label{tab:pool-size}
\end{table}

\begin{samepage}
\paragraph{Sensitivity to Candidate Pool Size.}
Table~\ref{tab:pool-size} compares \textit{Full Evaluation} and HarnessWorld on AppWorld for maximum candidate pool sizes $K\in\{2,4,8\}$.
Overall TGC increases for both methods across the three pool sizes tested.
HarnessWorld leads at $K=2$ and $K=4$.
When $K$ increases from 4 to 8, overall TGC increases by $10.2$ percentage points for \textit{Full Evaluation} and $4.4$ points for HarnessWorld.
At $K=8$, \textit{Full Evaluation} leads by $4.1$ percentage points.

Doubling $K$ from 4 to 8 doubles the number of candidate edits that \textit{Full Evaluation} tests on held-in tasks.
HarnessWorld continues to test one edit per round.
Across the three pool sizes, HarnessWorld uses $3{,}234$ scored task executions, while its total GPU hours increase from $73.4$ to $116.9$.
At $K=8$, it uses $62.8\%$ fewer GPU hours than \textit{Full Evaluation}.
\par\end{samepage}


\section{Initial AppWorld Harness}
\label{app:prompts}

We build the initial AppWorld harness $H_0$ for the Task Agent using LangChain's Deep Agents SDK.\footnote{We use version 0.7.13 of the \texttt{deepagents} Python package. See \url{https://github.com/langchain-ai/deepagents}.}
As shown in Figure~\ref{fig:app-initial-harness}, we supply an AppWorld-specific system prompt and a Python execution tool.
We install four prompt middleware components for bootstrapping, execution, verification, and failure recovery.
Each starts with an empty instruction string.

Table~\ref{tab:appworld-edit-hooks} lists the registered hooks through which the Proposer can modify the harness during evolution.

\begin{figure}[!t]
    \centering
    \begingroup
    \definecolor{harnessblue}{HTML}{214C73}
    \definecolor{harnessborder}{HTML}{B4CBE0}
    \definecolor{harnessband}{HTML}{E5F0FB}
    \setlength{\fboxsep}{0pt}
    \setlength{\fboxrule}{0.9pt}
    \newcommand{\harnesslabel}[1]{{\color{harnessblue}\sffamily\bfseries #1}}
    \newcommand{\harnessrow}[2]{\noindent\strut #1\hfill #2\par}
    \fcolorbox{harnessborder}{white}{%
      \begin{minipage}{\dimexpr\columnwidth-2\fboxrule\relax}
        \fontsize{9}{10.4}\selectfont
        \colorbox{harnessband}{%
          \makebox[\linewidth][l]{\rule[-6pt]{0pt}{16pt}\hspace{6pt}%
            \harnesslabel{Initial AppWorld harness $H_0$}}}\par
        \nointerlineskip
        \noindent\hspace*{6pt}%
        \begin{minipage}{\dimexpr\linewidth-12pt\relax}
          \raggedright
          \strut\harnesslabel{System prompt} (excerpt)\par
          You are an autonomous AppWorld assistant. Complete the supervisor task
          through multi-turn calls to \texttt{execute\_appworld\_python}.\strut\par
          \harnessrow{\harnesslabel{Environment tool}}{\texttt{execute\_appworld\_python}}
          \harnessrow{\harnesslabel{Prompt middleware}}{4 components installed}
          {\color{harnessborder}\hrule height 0.8pt}
          \harnessrow{\harnesslabel{Custom setting}}{\harnesslabel{Initial value}}
          {\color{harnessborder}\hrule height 0.5pt}
          \harnessrow{Subagents}{\texttt{[]}}
          \harnessrow{Skills, memory sources, and permission rules (each)}{\texttt{[]}}
          \harnessrow{Interrupt settings}{\texttt{None}}
          \harnessrow{Extra instruction text per component}{\texttt{""}}
        \end{minipage}%
      \end{minipage}}
    \endgroup
    \caption{Initial configuration of the AppWorld Task Agent harness. Deep Agents provides built-in file system tools and a \texttt{general-purpose} subagent by default.}
    \label{fig:app-initial-harness}
\end{figure}

\begin{table}[htbp]
    \centering
    \footnotesize
    \begin{tabular}{@{}p{0.26\columnwidth}@{\hspace{5pt}}p{\dimexpr0.74\columnwidth-5pt\relax}@{}}
    \toprule
    \textbf{Component} & \textbf{Registered hooks}\\
    \midrule
    \raggedright Prompts and instructions & \raggedright \mbox{\texttt{build\_system\_prompt}}, \mbox{\texttt{build\_bootstrap\_instruction}}, \mbox{\texttt{build\_execution\_instruction}}, \mbox{\texttt{build\_verification\_instruction}}, \mbox{\texttt{build\_failure\_recovery\_instruction}}\tabularnewline[2pt]
    \raggedright Tools & \raggedright \mbox{\texttt{build\_tools}}\tabularnewline[2pt]
    \raggedright Middleware & \raggedright \mbox{\texttt{middleware\_policy}}\tabularnewline[2pt]
    \raggedright Subagents & \raggedright \mbox{\texttt{build\_subagents}}, \mbox{\texttt{subagent\_call\_policy}}\tabularnewline[2pt]
    \raggedright Skills & \raggedright \mbox{\texttt{build\_skills}}, \mbox{\texttt{skill\_bundle}}\tabularnewline[2pt]
    \raggedright Permissions and interrupts & \raggedright \mbox{\texttt{build\_permissions}}, \mbox{\texttt{build\_interrupt\_on}}\tabularnewline[2pt]
    \bottomrule
    \end{tabular}
    \caption{Registered edit hooks for the AppWorld harness.}
    \label{tab:appworld-edit-hooks}
\end{table}


\section{Backbone Generalization and Unseen Test Evaluation}
\label{app:compatibility-test}

\paragraph{Backbone Generalization.}
We conduct separate harness evolution runs on AppWorld with \mbox{Qwen3.8-27B}, Qwen3.5-9B\footnote{\url{https://huggingface.co/Qwen/Qwen3.5-9B}}, and Gemma-4-31B-it\footnote{\url{https://huggingface.co/google/gemma-4-31B-it}}.
In each HarnessWorld run, the Task Agent, Proposer, Behavior Descriptor, and World Model share the same backbone.

As shown in Table~\ref{tab:app-compatibility-test}, HarnessWorld achieves higher TGC than both the initial harness $H_0$ and \textit{Frozen WM (Pointwise)} on the held-out validation and unseen test splits for all three backbones.
The gains over \textit{Frozen WM (Pointwise)} are largest with Qwen3.8-27B and smallest with Qwen3.5-9B on both splits.
With Gemma-4-31B-it, HarnessWorld improves TGC over \textit{Frozen WM (Pointwise)} by $9.6$ percentage points on the validation split and $6.0$ percentage points on the test split.

\begin{table}[t]
    \centering
    \small
    \setlength{\tabcolsep}{1.667pt}
    \renewcommand{\arraystretch}{1.12}
    \resizebox{\columnwidth}{!}{%
    \begin{tabular}{lcc}
        \toprule
        \textbf{Backbone / Method}
        & \textbf{Held-out} $\uparrow$
        & \textbf{Unseen Test} $\uparrow$ \\
        \midrule

        \multicolumn{3}{l}{\textit{Qwen3.8-27B}} \\
        \hspace{0.8em}Initial Harness ($H_0$)
        & $38.6$ & $34.8$ \\
        \hspace{0.8em}Full Evaluation
        & $\mathbf{71.9}$ & $56.3$ \\
        \hspace{0.8em}Frozen WM (Pointwise)
        & $46.5$ & $41.1$ \\
        \hspace{0.8em}Frozen WM (Multi-Step)
        & $54.4$ & $47.9$ \\
        \hspace{0.8em}Online WM (Single-Step)
        & $57.0$ & $53.0$ \\
        \rowcolor{green!8}
        \hspace{0.8em}HarnessWorld
        & $71.1$ & $\mathbf{58.9}$ \\
        \cmidrule(lr){1-3}

        \multicolumn{3}{l}{\textit{Qwen3.5-9B}} \\
        \hspace{0.8em}Initial Harness ($H_0$)
        & $13.2$ & $11.0$ \\
        \hspace{0.8em}Frozen WM (Pointwise)
        & $16.7$
        & $16.4$ \\
        \rowcolor{green!8}
        \hspace{0.8em}HarnessWorld
        & $\mathbf{20.2}$
        & $\mathbf{18.2}$ \\
        \cmidrule(lr){1-3}

        \multicolumn{3}{l}{\textit{Gemma-4-31B-it}} \\
        \hspace{0.8em}Initial Harness ($H_0$)
        & $33.3$ & $30.1$ \\
        \hspace{0.8em}Frozen WM (Pointwise)
        & $38.6$ & $37.2$ \\
        \rowcolor{green!8}
        \hspace{0.8em}HarnessWorld
        & $\mathbf{48.2}$ & $\mathbf{43.2}$ \\

        \bottomrule
    \end{tabular}%
    }
    \caption{AppWorld TGC (\%) on the held-out validation split and the unseen \texttt{test\_normal} split across three backbones from the Qwen and Gemma families.}
    \label{tab:app-compatibility-test}
\end{table}

\begin{table}[!ht]
    \centering
    \small
    \setlength{\tabcolsep}{1.667pt}
    \renewcommand{\arraystretch}{1.12}
    \resizebox{\columnwidth}{!}{%
    \begin{tabular}{lcc}
        \toprule
        \textbf{Method} & \textbf{Held-out} $\uparrow$ & \textbf{Unseen Test} $\uparrow$ \\
        \midrule
        Initial Harness ($H_0$) & $34.5$ & $22.5$ \\
        Full Evaluation & $\mathbf{46.9}$ & $38.0$ \\
        Frozen WM (Pointwise) & $36.3$ & $26.5$ \\
        Frozen WM (Multi-Step) & $41.9$ & $34.4$ \\
        Online WM (Single-Step) & $40.2$ & $29.0$ \\
        \rowcolor{green!8}
        HarnessWorld & $45.1$ & $\mathbf{40.7}$ \\
        \bottomrule
    \end{tabular}%
    }
    \caption{Mean Final Score on held-out and unseen ScienceWorld variants with Qwen3.8-27B.}
    \label{tab:scienceworld-unseen}
\end{table}

\begin{table*}[t]
    \centering
    \small
    \setlength{\tabcolsep}{10.2pt}
    \renewcommand{\arraystretch}{1.12}
    \resizebox{\textwidth}{!}{%
    \begin{tabular}{cclcccccc}
        \toprule
        \multirow{2.2}{*}{\textbf{Pool}}
        & \multirow{2.2}{*}{\textbf{Candidate}}
        & \multirow{2.2}{*}{\textbf{Selected by}}
        & \multicolumn{4}{c}{\textbf{Predicted held-in TGC (\%)}}
        & \textbf{Path} & \textbf{Observed} \\
        \cmidrule(lr){4-7}
        & & & Step 1 & Step 2 & Step 3 & Step 4
        & \textbf{value} & \textbf{TGC (\%)} \\
        \midrule
        & C4 & One-Step & $\mathbf{43.67}$ & $37.00$ & $39.00$ & $38.00$ & $41.68$ & $\mathbf{41.67}$ \\
        \rowcolor{green!8}
        \cellcolor{white}\multirow{-2}{*}{$2$}
        & C3 & Multi-Step & $42.67$ & $45.00$ & $46.00$ & $48.00$ & $\mathbf{43.68}$ & $34.44$ \\
        \cmidrule(lr){1-9}
        & C2 & One-Step & $\mathbf{51.00}$ & $50.00$ & $50.00$ & $49.00$ & $50.62$ & $\mathbf{39.44}$ \\
        \rowcolor{green!8}
        \cellcolor{white}\multirow{-2}{*}{$5$}
        & C4 & Multi-Step & $49.00$ & $56.00$ & $56.00$ & $59.00$ & $\mathbf{51.48}$ & $20.00$ \\
        \cmidrule(lr){1-9}
        & C2 & One-Step & $\mathbf{55.00}$ & $54.00$ & $54.00$ & $53.00$ & $54.62$ & $19.44$ \\
        \rowcolor{green!8}
        \cellcolor{white}\multirow{-2}{*}{$7$}
        & C4 & Multi-Step & $\mathbf{55.00}$ & $55.00$ & $56.00$ & $58.00$ & $\mathbf{55.24}$ & $\mathbf{42.22}$ \\
        \bottomrule
    \end{tabular}%
    }
    \caption{AppWorld candidate pools in which one-step and multi-step scoring select different edits. Path value is the weighted average of predicted scores. Observed TGC measures held-in performance after the first edit.}
    \label{tab:lookahead-ranking}
\end{table*}

\paragraph{Unseen Test Evaluation.}
With Qwen3.8-27B, we evaluate the initial harness $H_0$ and the final harness retained by each of five methods on independent test sets.
We use the held-out validation splits for edit acceptance during evolution and evaluate the retained harnesses on the test splits to assess generalization to unseen task instances.
Tables~\ref{tab:app-compatibility-test} and~\ref{tab:scienceworld-unseen} report the test results alongside the corresponding validation scores from Table~\ref{tab:main-results}.

For AppWorld, we use all 168 tasks in the official \texttt{test\_normal} split.
For ScienceWorld, we select four unseen variants from the official \texttt{test} split for each of the 30 task types used during evolution, yielding 120 test instances.
Within each benchmark, we evaluate all harnesses on the same test instances and average the scores from two rollouts per instance.
Each ScienceWorld rollout is limited to 100 steps.

On both benchmarks, \textit{Full Evaluation} ranks first and HarnessWorld second on the held-out validation split.
Their ranking reverses on the unseen test set, while the remaining four harnesses retain their relative order within each benchmark.


\section{Analysis of Multi-Step Lookahead}
\label{app:lookahead-analysis}

\subsection{One-Step and Multi-Step Candidate Rankings}
\label{app:ranking-comparison}

\paragraph{Experimental Setup.}
We examine whether considering predicted performance beyond the first edit changes which candidate HarnessWorld selects for real evaluation.
We hold the World Model fixed at the final checkpoint in Figure~\ref{fig:online-gain}, obtained after training on nine observed edit transitions.
For each candidate in the 10 AppWorld pools from Table~\ref{tab:selection-quality}, we independently regenerate one hypothetical edit path from the original parent state.
Both scoring rules use the same path for each candidate.
One-step scoring uses the predicted first-step held-in TGC, whereas multi-step scoring uses the weighted average of predicted held-in TGC along the path.
Both rules break ties in proposal order.

Following Section~\ref{sec:lookahead}, we set the maximum lookahead depth to four and limit the effective depth to the number of rounds remaining in the original run.
We exclude the final pool because the two scoring rules coincide when only one step remains.
We evaluate the selections using the held-in scores recorded by \textit{Full Evaluation}, without further task executions or model updates.

\paragraph{Results.}
The two rules produce different rankings in five of the nine eligible pools.
Table~\ref{tab:lookahead-ranking} shows the three pools in which the top-ranked edit also changes.
In Pools~2 and~5, higher predicted TGC at later steps offsets first-step deficits of $1.00$ and $2.00$ percentage points, respectively.
In Pool~7, C2 and C4 both have a predicted first-step TGC of $55\%$, but C4 has the higher path value.

The edits selected by multi-step scoring yield lower observed held-in TGC in Pools~2 and~5 and higher TGC in Pool~7.
Averaged over these three pools, observed first-step TGC is $1.30$ percentage points lower under multi-step scoring.

\subsection{A Paired Case Study of Delayed Gains}
\label{app:delayed-gains}

\begin{figure*}[!t]
    \centering
    \includegraphics[width=\textwidth]{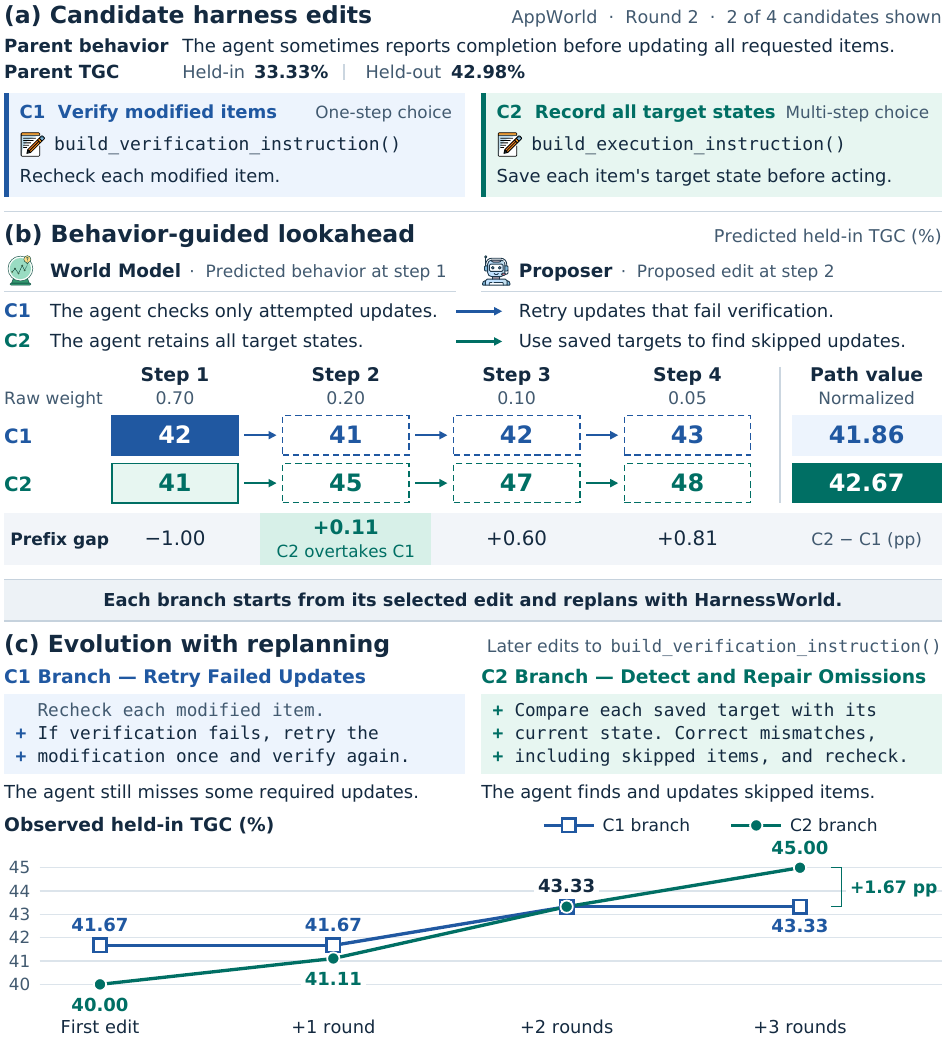}
    \caption{\textbf{A paired case study of delayed gains on AppWorld.} (a) Among four candidate edits proposed in round~2 of a separate \textit{Full Evaluation} run, one-step scoring selects C1 and multi-step scoring selects C2. (b) Predicted behaviors guide subsequent edit proposals. The prefix gap in normalized path value (C2 $-$ C1) becomes positive at depth two. (c) Both branches replan with HarnessWorld after the first edit. C2 initially trails C1 by 1.67 percentage points in held-in TGC but leads by the same margin after three additional rounds.}
    \label{fig:appworld-paired-edits}
\end{figure*}

\paragraph{Experimental Setup.}
We examine four candidates from round~2 of a separate \textit{Full Evaluation} run on AppWorld.
We apply the scoring rules from Appendix~\ref{app:ranking-comparison} using the same World Model checkpoint and a maximum lookahead depth of four.
Under the parent harness, the agent sometimes reports completion before updating all requested items.
As Figure~\ref{fig:appworld-paired-edits} shows, one-step scoring selects C1, which instructs the agent to verify each modified item.
Multi-step scoring selects C2, which instructs the agent to record the intended state of each item before execution.

Both edits satisfy the acceptance criterion in Section~\ref{sec:online-learning}.
C1 and C2 raise held-in TGC from $33.33\%$ to $41.67\%$ and $40.00\%$, respectively.
Both raise held-out TGC from $42.98\%$ to $49.12\%$.
After the first edit, both branches run HarnessWorld for three more rounds.
Each branch replans independently and uses only its own held-in feedback for subsequent World Model updates.

\paragraph{Results.}
At the first step, the World Model predicts a held-in TGC of $42\%$ for C1 and $41\%$ for C2.
For C1, it predicts that the agent checks only attempted updates, so the Proposer suggests retrying updates that fail verification.
For C2, it predicts that the agent retains all target states, so the Proposer suggests using them to detect skipped updates.

At the second step, predicted held-in TGC is $45\%$ for C2 and $41\%$ for C1.
With weights of $0.70$ and $0.20$ for the first two steps, this four-point advantage offsets C2's initial one-point deficit.
C2 leads by $0.11$ percentage points in normalized path value at depth two.
At depth four, multi-step scoring selects C2 with a path value of $42.67$, compared with $41.86$ for C1.

As shown in Figure~\ref{fig:appworld-paired-edits}(c), the C2 branch initially trails the C1 branch by $1.67$ percentage points in held-in TGC.
The gap narrows to $0.56$ percentage points after one additional round and closes after two, when both branches reach $43.33\%$.
After the third round, the C2 branch reaches $45.00\%$ while the C1 branch remains at $43.33\%$.

The later edits to the verification instructions differ in scope.
In the C1 branch, the agent retries updates that fail verification, but it can still overlook items it never attempted to modify.
In the C2 branch, a later edit instructs the agent to compare each item's current state with the target state recorded before execution.
This allows the agent to detect and correct omissions.


\section{Offline and Online World Model Adaptation}
\label{app:wm-adaptation}

\paragraph{Motivation.}
Prior work on language agents has used execution feedback for in-context calibration~\cite{lin2026languagemodelslearnimprove} and online parameter updates~\cite{lu2026ascentonlinetesttimetraining}.
We ask whether feedback from a separate evolution run can replace or complement feedback from the current run when adapting the World Model.

\paragraph{Experimental Setup.}
We compare seven World Model configurations on AppWorld using Qwen3.8-27B.
Each run spans $T=10$ rounds with at most $K=4$ candidate edits per round.
To exclude multi-step lookahead, we set $D=1$ and rank candidates by predicted first-step held-in TGC.
We follow the evaluation protocol in Section~\ref{sec:experimental-setup} and the acceptance criterion in Section~\ref{sec:online-learning}.

All four configurations with historical feedback use the same nine observed edit transitions from a separate \textit{Full Evaluation} run.
We derive their behavior and outcome states solely from held-in tasks.

\textit{Offline In-Context WM} keeps the World Model frozen and includes all nine transitions as fixed examples in its context.
For \textit{Offline WM (Single-Step)}, we add the nine historical transitions to the training set one at a time before evolution. After each addition, we train the same LoRA adapter for three epochs on all transitions accumulated so far. The adapter remains frozen throughout evolution.

Both hybrid configurations update the LoRA adapter on transitions observed during the current run.
\textit{Offline + Online WM} starts from the adapter trained by \textit{Offline WM (Single-Step)}.
\textit{Offline In-Context + Online WM} uses the historical transitions only as fixed examples in the World Model's context.

We reuse the results from Table~\ref{tab:main-results} for \textit{Frozen WM (Pointwise)}, \textit{Online In-Context WM}, and \textit{Online WM (Single-Step)} as defined in Section~\ref{sec:experimental-setup}.

\begin{table}[!ht]
    \centering
    \footnotesize
    \setlength{\tabcolsep}{2.5pt}
    \renewcommand{\arraystretch}{1.15}
    \resizebox{\columnwidth}{!}{%
    \begin{tabular}{@{}lccc@{}}
        \toprule
        \textbf{Method} & \textbf{Held-in}\,$\uparrow$ & \textbf{Held-out}\,$\uparrow$ & \textbf{Overall}\,$\uparrow$ \\
        \midrule
        Frozen WM (Pointwise) & $41.1$ & $46.5$ & $43.2$ \\
        \cmidrule(lr){1-4}
        Offline In-Context WM & $41.7$ & $42.1$ & $41.8$ \\
        Offline WM (Single-Step) & $38.3$ & $43.0$ & $40.1$ \\
        Offline + Online WM & $36.7$ & $47.4$ & $40.8$ \\
        Offline In-Context + Online WM & $43.3$ & $49.1$ & $45.6$ \\
        \cmidrule(lr){1-4}
        Online In-Context WM & $42.8$ & $\mathbf{61.4}$ & $50.0$ \\
        Online WM (Single-Step) & $\mathbf{55.0}$ & $57.0$ & $\mathbf{55.8}$ \\
        \bottomrule
    \end{tabular}%
    }
    \caption{\textbf{Offline and online World Model adaptation on AppWorld.} Each row reports TGC (\%) for the final harness retained after 10 rounds of one-step selection.}
    \label{tab:wm-adaptation}
\end{table}

\paragraph{Results.}
In Table~\ref{tab:wm-adaptation}, both methods using only historical feedback for adaptation score below the frozen baseline of $43.2\%$ overall TGC.
For in-context adaptation, overall TGC is $41.8\%$ with historical feedback and $50.0\%$ with feedback from the current run.
For parameter updates, the corresponding scores are $40.1\%$ and $55.8\%$.
\textit{Online WM (Single-Step)} ranks first overall, while \textit{Online In-Context WM} achieves the highest held-out TGC at $61.4\%$.

Starting from the same offline adapter, the run with online updates ends with higher held-out TGC than the run with a frozen adapter, at $47.4\%$ compared with $43.0\%$.
Its final held-in TGC is lower, at $36.7\%$ compared with $38.3\%$.
Overall TGC is $40.8\%$ with online updates and $40.1\%$ without them.
Using the historical transitions as context during online training yields $45.6\%$ overall TGC.
Neither combination surpasses online training alone in overall TGC under one-step selection.


\section{Online Adaptation of the Proposer}
\label{app:proposer-adaptation}

\paragraph{Motivation.}
Execution feedback can inform both the generation and selection of harness edits.
HarnessWorld uses observed edit transitions to update the World Model, which guides candidate selection through multi-step lookahead.
An alternative is to use edits that improve task performance as supervision for the Proposer.
We compare these two strategies on AppWorld.

\paragraph{Experimental Setup.}
We use Qwen3.8-27B on AppWorld with at most $K=4$ candidate edits per round and $T=10$ evolution rounds.
We follow the evaluation protocol in Section~\ref{sec:experimental-setup} and the acceptance criterion in Section~\ref{sec:online-learning}.
All three methods use a maximum lookahead depth of $D=4$ and the path weights in Table~\ref{tab:app-hyperparams}.

\textit{Online Proposer (Multi-Step)} keeps the World Model frozen and updates the Proposer online through LoRA fine-tuning.
We add an evaluated edit to the replay buffer only if it strictly improves held-in TGC over the parent harness.
After each real evaluation, if the buffer is nonempty and another evolution round remains, we fine-tune the Proposer on all edits accumulated in the buffer.
The updated Proposer generates both initial candidate edits and hypothetical follow-up edits.
We use the LoRA training settings reported in Table~\ref{tab:app-hyperparams}.

We reuse the results for \textit{Frozen WM (Multi-Step)} and HarnessWorld from Table~\ref{tab:main-results}.

\begin{table}[!ht]
    \centering
    \footnotesize
    \setlength{\tabcolsep}{2.5pt}
    \renewcommand{\arraystretch}{1.15}
    \resizebox{\columnwidth}{!}{%
    \begin{tabular}{lccc}
        \toprule
        \textbf{Method} & \textbf{Held-in}\,$\uparrow$ & \textbf{Held-out}\,$\uparrow$ & \textbf{Overall}\,$\uparrow$ \\
        \midrule
        Frozen WM (Multi-Step) & $48.9$ & $54.4$ & $51.0$ \\
        Online Proposer (Multi-Step) & $51.1$ & $55.3$ & $52.7$ \\
        \rowcolor{green!8}
        \textbf{HarnessWorld} & $\mathbf{58.9}$ & $\mathbf{71.1}$ & $\mathbf{63.6}$ \\
        \bottomrule
    \end{tabular}%
    }
    \caption{\textbf{Online adaptation of the Proposer and the World Model on AppWorld.} Each row reports TGC~(\%) for the final harness retained after \mbox{10 evolution rounds}.}
    \label{tab:proposer-adaptation}
\end{table}

\paragraph{Results.}
Table~\ref{tab:proposer-adaptation} shows that online Proposer updates increase overall TGC from $51.0\%$ to $52.7\%$ relative to \textit{Frozen WM (Multi-Step)}.
With the same lookahead depth, HarnessWorld achieves $63.6\%$ overall TGC, exceeding \textit{Online Proposer (Multi-Step)} by $10.9$ percentage points.

The two adaptation strategies use different supervision.
The Proposer learns from edits with positive observed gains, whereas the World Model learns from observed transitions for both accepted and rejected edits.
Under these settings, updating the World Model yields higher final performance than training the Proposer on successful edits.


\section{HarnessWorld Algorithm}
\label{app:algorithm}

Algorithm~\ref{alg:harnessworld} summarizes one run of HarnessWorld.
When at least one candidate is eligible, HarnessWorld evaluates only the harness produced by the first edit of the highest-scoring path.
Scores on both splits determine acceptance.
Each evaluated edit contributes its observed held-in transition to the cumulative experience set, whether accepted or rejected.

\begin{algorithm*}[t]
\caption{HarnessWorld: Lookahead Planning and Online World Model Learning}
\label{alg:harnessworld}
\small
\begin{algorithmic}[1]

\Require Initial harness $H_0$, task-domain description $C_X$, initial World Model $W_{\theta_0}$
\Require Fixed Task Agent backbone, fixed Proposer $P_{\psi}$, fixed Behavior Descriptor
\Require Held-in and held-out task sets, evolution rounds $T$,
candidate limit $K$, maximum lookahead depth $D$, path weights $\mathbf{w}$,
$R_{\mathrm{eval}}$ rollouts per task for each real evaluation

\State Evaluate $H_0$ on held-in tasks to obtain $B_0$ from execution traces and $O_0$ from performance measurements
\State Set $S_0\gets(H_0,B_0,O_0)$. Evaluate $H_0$ on held-out tasks and record $Y_0^{\mathrm{out}}\gets q_{\mathrm{out}}(H_0)$
\State Initialize $\mathcal{D}_0\gets\varnothing$

\For{$t=0,\ldots,T-1$}

    \State $(H_t,B_t,O_t)\gets S_t$
    \State $(S_{t+1},Y_{t+1}^{\mathrm{out}},\theta_{t+1},\mathcal{D}_{t+1})
    \gets(S_t,Y_t^{\mathrm{out}},\theta_t,\mathcal{D}_t)$

    \State Sample up to $K$ candidate edits from $P_{\psi}(\cdot\mid C_X,S_t)$
    \State Remove invalid and duplicate edits to obtain $\mathcal{E}_t$ in proposal order
    \State Set $D_t\gets\min(D,T-t)$ and
    $\mathcal{I}_t\gets\varnothing$

    \For{each candidate edit $\Delta H_t^k\in\mathcal{E}_t$}

        \State Initialize $\widehat{S}_{t,0}^{k}\gets S_t$,
        $H_{t,0}^{k}\gets H_t$,
        $\Delta H_{t,1}^{k}\gets\Delta H_t^k$
        \State Set $L_t^k\gets0$ and initialize the set of visited harnesses
        $\mathcal{V}_t^k\gets\{H_t\}$

        \For{$d=1,\ldots,D_t$}

            \State $H_{t,d}^{k}\gets
            \operatorname{Apply}
            (H_{t,d-1}^{k},\Delta H_{t,d}^{k})$

            \If{$H_{t,d}^{k}\in\mathcal{V}_t^k$}
                \State \textbf{break}
            \EndIf

            \State $(\widehat{B}_{t,d}^{k},
            \widehat{O}_{t,d}^{k})\gets
            W_{\theta_t}(C_X,\widehat{S}_{t,d-1}^{k},
            \Delta H_{t,d}^{k})$

            \If{the prediction is invalid}
                \State \textbf{break}
            \EndIf

            \State $\widehat{S}_{t,d}^{k}\gets
            (H_{t,d}^{k},\widehat{B}_{t,d}^{k},
            \widehat{O}_{t,d}^{k})$
            \State $L_t^k\gets d$ and
            $\mathcal{V}_t^k\gets
            \mathcal{V}_t^k\cup\{H_{t,d}^{k}\}$

            \If{$d<D_t$}
                \State Sample $\Delta H_{t,d+1}^{k}
                \sim P_{\psi}(\cdot\mid C_X,\widehat{S}_{t,d}^{k})$
                \If{no valid follow-up edit is generated}
                    \State \textbf{break}
                \EndIf
            \EndIf

        \EndFor

        \If{$L_t^k\geq1$}
            \State $\widetilde{Y}_{t,d}^k\gets q_{\mathrm{in}}(\widehat{O}_{t,\min(d,L_t^k)}^k)$ for $d=1,\ldots,D_t$
            \State $V_t^k\gets\bigl(\sum_{d=1}^{D_t}w_d\widetilde{Y}_{t,d}^k\bigr)/\bigl(\sum_{d=1}^{D_t}w_d\bigr)$
            \State $\mathcal{I}_t\gets
            \mathcal{I}_t\cup\{k\}$
        \EndIf

    \EndFor

    \If{$\mathcal{I}_t=\varnothing$}
        \State \textbf{continue}
    \EndIf

    \State $k^{*}\gets
    \arg\max_{k\in\mathcal{I}_t}V_t^k$
    with ties resolved by proposal order

    \State $H_{t+1}^{k^{*}}\gets H_{t,1}^{k^{*}}$
    \State Evaluate $H_{t+1}^{k^{*}}$ on held-in tasks to obtain $B_{t+1}^{k^{*}}$ from traces and $O_{t+1}^{k^{*}}$ from performance measurements
    \State $S_{t+1}^{k^{*}}\gets(H_{t+1}^{k^{*}},B_{t+1}^{k^{*}},O_{t+1}^{k^{*}})$
    \State Evaluate $H_{t+1}^{k^{*}}$ on held-out tasks and record $Y_{t+1}^{k^{*},\mathrm{out}}\gets q_{\mathrm{out}}(H_{t+1}^{k^{*}})$

    \If{$q_{\mathrm{in}}(O_{t+1}^{k^{*}})
    \geq q_{\mathrm{in}}(O_t)$ and
    $Y_{t+1}^{k^{*},\mathrm{out}}\geq Y_t^{\mathrm{out}}$, with at least one
    inequality being strict}

        \State $a_t\gets1$
        \State $(S_{t+1},Y_{t+1}^{\mathrm{out}})
        \gets(S_{t+1}^{k^{*}},Y_{t+1}^{k^{*},\mathrm{out}})$

    \Else
        \State $a_t\gets0$
    \EndIf

    \State $u_t\gets(C_X,S_t,\Delta H_t^{k^{*}})$ and $v_t\gets(B_{t+1}^{k^{*}},O_{t+1}^{k^{*}})$
    \State $\mathcal{D}_{t+1}\gets
    \mathcal{D}_t\cup\{(u_t,v_t)\}$

    \If{$t<T-1$}
        \State Obtain $\theta_{t+1}$ by updating only the LoRA parameters of $W_{\theta_t}$ on $\mathcal{D}_{t+1}$ using Equation~\ref{eq:online-loss}
    \EndIf

\EndFor

\State \Return the harness $H_T$ in $S_T$

\end{algorithmic}
\end{algorithm*}

\end{document}